\ifdefined\pdfminorversion\pdfminorversion=7\relax\fi
\documentclass{article}
\usepackage{microtype,graphicx,booktabs,hyperref}
\usepackage[preprint]{icml2026}
\usepackage{amsmath,amssymb,tabularx,xcolor,algorithm,algorithmic,capt-of}
\definecolor{link}{HTML}{155B84}
\hypersetup{colorlinks=true,allcolors=link,pdfauthor={Mohan Liu},pdftitle={Neural Network Programming Across Architectures and Modalities}}
\newcommand{\fn}[1]{\texttt{#1}}
\newcommand{\tip}{\fn{will\_tip()}}
\newcommand{\hold}{\fn{holding()}}
\newcommand{\op}{\operatorname}
\newcommand{\J}{\mathcal J}

\newcolumntype{L}{>{\raggedright\arraybackslash}X}
\newcommand{\tbl}{\centering\small\setlength{\tabcolsep}{4pt}\renewcommand{\arraystretch}{1.14}}
\icmltitlerunning{Neural Network Programming Across Architectures and Modalities}
\begin{document}
\twocolumn[
\icmltitle{Neural Network Programming Across Architectures and Modalities}
\begin{icmlauthorlist}
\icmlauthor{Mohan Liu}{hit}
\end{icmlauthorlist}
\icmlaffiliation{hit}{Harbin Institute of Technology, Harbin, China}
\icmlcorrespondingauthor{Mohan Liu}{\href{mailto:2025210693@stu.hit.edu.cn}{2025210693@stu.hit.edu.cn}}
\icmlkeywords{neural network programming, neural functions, semantic alignment, world models}
\vskip 0.3in
]
\printAffiliationsAndNotice{}
\begin{abstract}
A trained neural network contains many high-level functions that are difficult for humans to implement through conventional programming. A general mechanism for people to understand, extract, and invoke these functions directly has long been lacking. We propose a method for programming neural networks that uses techniques including unsupervised concept discovery and unpaired semantic alignment to help people understand a network's internal computations, construct new programs, and extend what the network can do.

In robotics, a model trained only on individual skills used this method to perform two composite tasks unseen during training with a 94\% success rate and no parameter updates. We discovered and invoked high-level functions within a world model, including one that determines whether a gripper is holding an object. When scenes changed, we used auxiliary visual observations to modify internal propositions, raising task success on LIBERO-Plus from 45.69\% to 77.32\%. In physical dynamics, simply combining a high-level function with binary search gave the model a new ability to compute the minimum force required to tip an object over. We also obtained promising results in audio, financial time series, and other domains.

Building on these findings, we implemented NFunc, a neural network programming system that provides a common programming interface and runtime for describing, encapsulating, invoking, and composing neural functions. People can independently extract, invoke, and combine high-level functions within neural networks to give them capabilities beyond their training objectives. This opens a line of research into how AI capabilities can grow beyond increases in model scale.
\end{abstract}

\section{Introduction}
Modern computers use finite hardware resources to perform an almost unlimited variety of tasks. Programmers can give a computer new capabilities by reorganizing and invoking existing operations without redesigning its hardware for each task. This separation between providing computational capacity and deciding how to use it makes programmability a central property of modern computers.

Neural networks also possess a rich set of computational capabilities. In learning a particular task, a network often develops internal representations, computational rules, and intermediate judgments on its own. A world model may distinguish a moving ball from a stationary one, an animal classifier may recognize features of the head and body, and a robotic arm model may detect contact between the gripper and an object. Such high-level functions are difficult to implement by hand. They typically remain inside the model, accessible primarily through predefined inputs and outputs. New tasks often require retraining, parameter adjustments, or new task modules. How many useful computations in a trained network remain undiscovered? Can we systematically extract them and program with them as we would with software functions?

We build a framework for neural network programming on the Neural State Machine (NSM) proposed by \citet{r1}. An NSM stores intermediate results in an explicit proposition memory during inference. These results can serve as premises for subsequent computation, providing a direct interface for observing, analyzing, and modifying the computation.

We construct an internal graph from relations among propositions, statistical dependencies, co-occurrences, and responses to interventions. Graph matching and prediction feedback establish semantic correspondences between propositions and natural language without paired examples. Using graphs of multiple propositions, we intervene on internal states, verify function, and screen for redundant computation to identify and extract neural functions.

We introduce dynamic addressing, a neural instruction set, and separate programmable memory. A Transformer-based neural compiler \citep{r2} translates language instructions or high-level programs into operations on internal computations. External programs can participate in generating, selecting, modifying, and combining intermediate propositions. Programmers can also embed extracted functions in conventional languages and use conditionals, loops, recursion, and numerical methods to build more complex computations.

We test these mechanisms in controlled environments, image classification, audio, financial time series, visual world models, and robotic manipulation. We also investigate architectures beyond NSMs, including conventional Transformers, convolutional networks, and recurrent networks. We find that some computations learned within a network can be identified, interpreted, manipulated, and invoked independently. These capabilities have implications for interpretability and AI safety, knowledge editing and continual learning, multimodal learning and knowledge transfer, compositional generalization, and algorithm discovery.

\paragraph{Contributions.}
\begin{enumerate}
\item We formalize neural functions and program execution in a framework that treats computations learned during training as resources that can be discovered, invoked, and composed.
\item We combine representation clustering, dependency analysis, semantic alignment, and causal intervention to identify, verify, and encapsulate computations behind explicit input and output interfaces.
\item We develop dynamic addressing, internal reads and writes, and both in-place and standalone function calls. Combining these calls with conventional programs enables new tasks while the target network remains frozen.
\item We implement NFunc, a common protocol, compiler, and development tools for describing and invoking functions from different networks alongside conventional code.
\end{enumerate}

\section{Related Work}
\paragraph{Memory, programs, and skills.}
Neural Turing machines and memory networks support reading and writing intermediate results \citep{r3,r4}. Later work introduced subroutine calls and arithmetic \citep{r5,r6,r7} and composed modules for visual reasoning \citep{r8,r9,r10}. Other approaches generate programs that invoke perception and control interfaces or select actions based on instructions and skill feasibility \citep{r11,r12,r13,r14}. We extract functions from trained networks for external programs to call. For example, a grasping program checks whether the gripper holds an object before deciding whether to retry.

\paragraph{Concepts and interventions.}
Concept discovery and concept bottlenecks help explain model outputs \citep{r15,r16,r17,r18,r19}. Sparse autoencoders can separate mixed features \citep{r24}, and causal interventions test whether those features affect later computations \citep{r20,r21,r22,r23}. Injecting function vectors can elicit specific behaviors in language models \citep{r25}. Activation interventions, parameter edits, external memory, and task vectors can also change behavior \citep{r26,r27,r28,r29,r30}. We study repeated calls from external programs. For instance, binary search supplies a different force on each call and narrows the interval using the returned tipping decision.

\paragraph{Alignment and world models.}
Contrastive image--text learning uses paired data, whereas unsupervised dictionary learning can recover correspondences from relations among concepts \citep{r38,r31,r32,r33}. Gromov--Wasserstein alignment compares distances within each space \citep{r34,r35}. Work on unsupervised disentanglement also addresses identifiability \citep{r37}. We use prediction feedback to distinguish structurally similar candidates and preserve ambiguity under exact symmetry.

World models support planning and control by predicting future states \citep{r40,r41,r42}. Related research covers self-supervised vision and prediction in representation space \citep{r43,r44,r45,r46,r47}, as well as predictor selection, dynamics calibration, and generalization under environmental change \citep{r36,r52,r53}. We hold the predictor and observations fixed and compare how intervention sites affect task outcomes.

\section{Neural Network Programmability}
\subsection{Definition}
We define neural network programmability as the ability of an external program to address, read, modify, invoke, and compose computational units and processes learned during training so that a network follows the program's logic while its parameters remain fixed.

Let $F_\theta$ denote a trained network with parameters $\theta$. Its original computation on input $x$ is
\begin{equation} y=F_\theta(x). \end{equation}
The computational units formed during training and their relationships define a graph
\begin{equation}\mathcal G_\theta=(\mathcal V_\theta,\mathcal E_\theta),\end{equation}
where $\mathcal V_\theta$ contains the units and $\mathcal E_\theta$ describes information flow and computational dependencies. For a subgraph $\mathcal G_i\subseteq\mathcal G_\theta$ with well-defined inputs, outputs, and a reusable computation, we call the mapping it implements a \emph{neural function}
\begin{equation} f_i:\mathcal X_i\to\mathcal Y_i. \end{equation}
A single unit can implement a function, or the computation may span multiple layers, sites, and inference rounds. Functions can share units and intermediate representations.

Let $\mathcal I$ be an instruction set for internal computations and $P$ a program over this set. At execution step $t$, let $H_t$ denote the network state and $M_t$ the separate program memory. For instruction $I_t\in\mathcal I$,
\begin{equation}
(H_{t+1},M_{t+1})=\mathcal T_\theta(H_t,M_t,I_t,x),
\end{equation}
where $\mathcal T_\theta$ combines the effects of external instructions and native computation. Instruction selection may depend on previous results and program state, supporting sequences, branches, loops, and function calls. The resulting computation is
\begin{equation}
y=\op{Execute}(F_\theta,P,x),\quad\theta=\text{constant}.
\end{equation}
The empty program $P_\varnothing$ must preserve the original behavior,
\begin{equation}
\op{Execute}(F_\theta,P_\varnothing,x)=F_\theta(x).
\end{equation}
Changing the program can change which units are invoked, where information flows, and what intermediate results are produced. A program can be written after training, and its full logic need never have appeared during training.

\subsection{Architecture}
\begin{figure*}[t]\centering
\includegraphics[width=\linewidth]{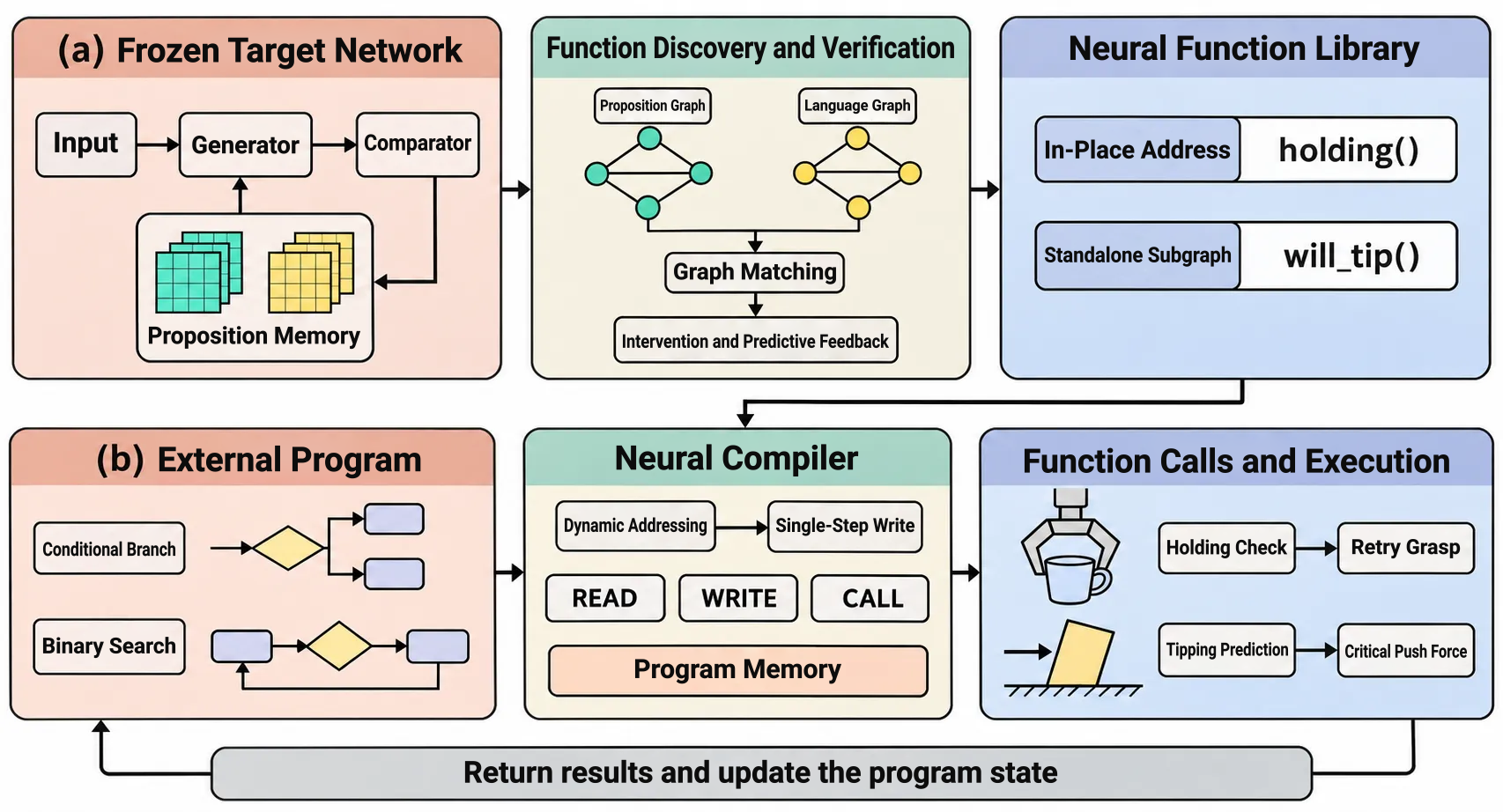}
\caption{Architecture of neural network programming. (a) We discover computational units in a trained network, align their meanings, and register callable computations as neural functions. (b) An external program invokes functions through the neural compiler and uses their results to guide subsequent computation. The examples check whether a robot holds an object and predict whether a body will tip.}\label{fig:arch}
\end{figure*}

Figure~\ref{fig:arch} shows two stages connected by a neural function library. Discovery identifies, interprets, and extracts learned computations. Execution organizes them into runnable programs.

In the NSM of \citet{r1}, an encoder maps inputs to internal representations. A generator combines these representations with existing memory to produce intermediate propositions. A comparator selects propositions and updates memory. Over successive rounds, earlier results become premises for later computations. Proposition memory lets external programs access and modify these computations.

Once training ends, we freeze the target network. The discovery module collects propositions across inputs and inference rounds. Unsupervised clustering and dependency analysis yield a proposition graph, which we align with a natural-language graph without paired examples. Interventions and prediction feedback then test what the propositions do and identify computations useful in their own right.
We encapsulate these computations and register them in the neural function library. Each entry specifies a description, inputs, outputs, and an internal address or subgraph. Users can invoke the function without knowing its neural implementation.

During execution, the compiler translates a program into internal instructions. Dynamic addressing locates their targets for reads, writes, and calls. For a write, the compiler predicts a proposition change in one step from the target representation and instruction arguments. Separate programmable memory stores arguments, intermediate results, and execution state so instructions can exchange information.

We support two invocation modes. \emph{In-place execution} accesses or modifies designated units while the original network runs. \emph{Standalone execution} extracts a subgraph that can run independently.

These functions can participate in conditionals, loops, search, and other conventional computations. A robot program can call \hold{} to decide whether to continue carrying an object or grasp again. Combining \tip{} from a dynamics network with binary search yields a program for computing the critical tipping force, even though the network was trained only to predict dynamics. The network supplies the learned computations, and the external program determines how to invoke, organize, and combine them.

\section{Neural Network Programming}
\subsection{Neural Function Discovery}
We freeze all parameters and collect intermediate propositions across many unlabeled observations. Let $p_{i,t,k}$ be the $k$th proposition generated in inference round $t$ for sample $i$. The collection is
\begin{equation}
\mathcal P=\{p_{i,t,k}\mid i\in N,t\in T,k\in K\}.
\end{equation}
The same computation may recur across samples, locations, and rounds. We center and normalize propositions separately by round, then cluster them jointly without supervision. We recluster heterogeneous groups locally to separate units with distinct response patterns.

Similar representations can serve different functions. We therefore examine how propositions respond to input conditions and influence subsequent computation. Holding input $x$ fixed and varying the remaining conditions from $c_0$ to $c_1$ gives the difference
\begin{equation}
\Delta P=P(x,c_1)-P(x,c_0).
\end{equation}
Repeating this comparison across samples isolates responses to particular input factors.

Next, with external inputs fixed, we suppress, amplify, or replace a candidate proposition and resume execution at the intervention site. Comparing results before and after intervention reveals effects on other propositions and the final output. For units $i$ and $j$, define
\begin{equation}
A_{ij}=\mathbb E_x\!\left[d\!\left(h_j(x),h_j^{\mathcal I_i}(x)\right)\right],
\end{equation}
where $\mathcal I_i$ intervenes on unit $i$ and $h_j$ denotes the response of unit $j$.

We combine co-occurrence, temporal dependencies, and intervention results into a directed graph $G_P=(V_P,E_P)$. Nodes represent discovered units and edges encode their influence on one another.

For a useful computation, we trace upstream dependencies from its target node. We progressively remove candidate branches and compare the target's responses across inputs. If removing a branch causes the deviation to exceed tolerance, we retain that branch and its necessary dependencies \citep{r23}. The objective is
\begin{equation}
\min_{S\subseteq G_F}\op{Cost}(S)
\quad\text{s.t.}\quad\mathbb E_x[d(f_S(x),f(x))]\leq\epsilon,
\end{equation}
where $G_F$ is the original graph, $f$ the target computation, and $f_S$ the candidate subgraph's output. Iterative screening and functional verification approximate this search. We obtain functions with explicit dependencies and access sites. We extract independently executable subgraphs and access the remaining functions by address in the original network.

\subsection{Unpaired Semantic Alignment}
We use relationships among discovered units to link them to natural language. A pretrained language or word embedding model supplies a candidate dictionary for the task domain,
\begin{equation}\mathcal W=\{w_1,w_2,\ldots,w_m\}.\end{equation}
The dictionary may contain concepts the network has never learned, and some units may lack an exact lexical counterpart. A proposition may encode several concepts whose influence on later computation varies with context.

Given cluster centers $\{p_i\}_{i=1}^n$ and word embeddings $\{e_a\}_{a=1}^m$, we compute within-space relation matrices
\begin{equation}
D^P_{ij}=d_P(p_i,p_j),\quad D^L_{ab}=d_L(e_a,e_b).
\end{equation}
Relations may reflect representation distances, co-occurrence probabilities, temporal relations, or functional dependencies. We normalize distance scales separately so that matching can accommodate global translations, rotations, and scale differences.

In the probabilistic translation matrix $\Pi\in\mathbb R_{\geq0}^{n\times m}$, $\Pi_{ia}$ measures the strength of a candidate match between $p_i$ and $w_a$. We initialize matches by minimizing structural discrepancy \citep{r34,r35},
\begin{equation}
\min_{\Pi\in\mathcal U}\sum_{i,j,a,b}
\bigl|D^P_{ij}-D^L_{ab}\bigr|^2\Pi_{ia}\Pi_{jb}.
\end{equation}
The feasible set $\mathcal U$ allows partial matching. Retaining multiple candidates and an unmatched state avoids forcing unknown propositions into existing vocabulary.

Local symmetries or similar substructures can make matching ambiguous. We repeat sampling and matching and use correspondences stable across conditions as initial semantic anchors. For each word, we normalize candidate scores to obtain $q^{(0)}_{i\mid a}$. We read propositions from alternative addresses in the current context and construct candidate writes.

We test each write against subsequent observations. For original prediction $y_0$, post-write prediction $y_c$, and observation $y$, feedback is
\begin{equation}
\Delta\mathcal L_c=\ell(y_0,y)-\ell(y_c,y).
\end{equation}
For each word $w_a$, we divide mean candidate feedback by the largest absolute mean for that word to obtain $g_{ia}$. For words with remaining candidates, we update
\begin{equation}
q^{(r+1)}_{i\mid a}=
\frac{q^{(r)}_{i\mid a}\exp(g_{ia})}{\sum_j q^{(r)}_{j\mid a}\exp(g_{ja})}.
\end{equation}
When observations distinguish meanings, feedback adjusts the probabilities and stable matches join the anchor set. Candidates with identical predictive effects remain ambiguous. Appendix~H.1 ablates structural matching and observation feedback.

\subsection{Neural Compilation and Execution}\label{sec:compiler}
After alignment, we register units and subgraphs with verified functions. Each function specifies semantics, input and output formats, an address, and a computation.

The sites responsible for a function may vary with the input. Given an instruction embedding $q$ and current propositions $M=\{m_1,\ldots,m_K\}$, an addressing network scores their relevance and selects the highest-scoring locations,
\begin{align}
s&=A_\psi(q,M),\\
\J&=\op{TopK}(s,k).
\end{align}
Condition differences and internal interventions supply supervision. Comparing responses and predictions under a given condition and a reference condition identifies the participating sites. Fixed paths can use recorded addresses directly.

The Transformer compiler takes a semantic instruction, target representations, and program state. The program specifies the operation. The addressing module and one-step writer generate its arguments,
\begin{equation}
(o,\J,v)=C_\phi(I,M,R),
\end{equation}
where $I$ denotes the current instruction, $M$ network memory, $R$ program memory, $o$ the operation, $\J$ target addresses, and $v$ the operand. We define three primitives.
\begin{center}\tbl
\begin{tabularx}{\linewidth}{@{}llL@{}}
\toprule
Instruction & Definition & Effect\\\midrule
\fn{READ}&$r\gets M[\J]$&Read internal results.\\
\fn{WRITE}&$M[\J]\gets v$&Modify representations.\\
\fn{CALL}&$r\gets f(x)$&Run a registered function.\\\bottomrule
\end{tabularx}\end{center}

For a write, the compiler generates a change $\delta$ from the current state and target meaning and applies it selectively,
\begin{equation}
\widetilde m_j=\begin{cases}m_j+\delta_j,&j\in\J,\\m_j,&j\notin\J.\end{cases}
\end{equation}
The network resumes computation with these propositions.

Compiler training has two stages. First, the writer learns to predict measured proposition differences for elementary conditions in one step. Second, we write the predictions into the frozen network and compare its output $\widehat y_c$ with the original output $y_c$ under the target condition. The execution loss is
\begin{equation}
\mathcal L_{\mathrm{exec}}=\mathbb E[d(\widehat y_c,y_c)].
\end{equation}
Other conditions serve as negatives to distinguish instruction outcomes. Jointly optimizing proposition generation error and execution error teaches the compiler which operations produce the intended effects (Appendices~C.1 and H.2).

For instruction sequences, an external runtime maintains separate memory for arguments, return values, and persistent state. Network memory updates by its native mechanism. After each instruction, the runtime writes the result to a designated register and selects the next instruction according to program logic.

For context-dependent functions, the runtime accesses sites in the running network. For standalone subgraphs, it passes arguments directly and returns the result. Both modes expose the same interface. A program can thus use neural functions in conditionals, loops, recursion, and search. Given neural functions $\mathcal F$ and conventional operations $\mathcal O$,
\begin{equation}P\in\op{Compose}(\mathcal F,\mathcal O).\end{equation}
Once the basic instructions and interfaces are in place, both target and compiler remain frozen. New tasks change calls, arguments, and control flow.

\begin{algorithm}[t]
\caption{Neural network programming}\label{alg:main}
\footnotesize
\textbf{Inputs} Trained network $F_\theta$, unlabeled observations and successors $D$, candidate dictionary $W$, external program $P$\\
\textbf{Output} Program result $Y$
\begin{algorithmic}[1]
\STATE Freeze($F_\theta$)
\item[] \textbf{I. Neural function discovery}
\STATE $M\gets$ CollectPropositions($F_\theta,D$)
\STATE $C\gets$ Cluster(NormalizeByRound($M$))
\STATE $G_p\gets$ BuildDependencyGraph($C,F_\theta,D$)
\STATE $G_w\gets$ BuildSemanticGraph($W$)
\item[] \textbf{II. Semantic alignment}
\STATE $\Pi\gets$ GraphMatching($G_p,G_w$)
\REPEAT
\STATE $A\gets$ SelectCandidates($\Pi$)
\FOR{each candidate $a\in A$}
\STATE $Y_0\gets$ Predict($F_\theta,D$)
\STATE $Y_a\gets$ InterveneAndPredict($F_\theta,a,D$)
\STATE $r_a\gets\op{Loss}(Y_0,D_{\rm future})-\op{Loss}(Y_a,D_{\rm future})$
\ENDFOR
\STATE $\Pi\gets$ UpdateTranslation($\Pi,r$)
\UNTIL{Stable($\Pi$) or BudgetExhausted()}
\item[] \textbf{III. Function extraction}
\FOR{each validated function $f$}
\STATE $S\gets$ TraceDependencies($f$)
\STATE $S\gets$ PruneAndVerify($S$)
\STATE Register($f$, address, $S$, input, output)
\ENDFOR
\item[] \textbf{IV. Program execution}
\STATE $I\gets$ Compile($P$, FunctionLibrary)
\STATE $R\gets$ InitializeProgramMemory()
\WHILE{not Terminated($I$)}
\STATE instruction $\gets$ NextInstruction($I,R$)
\STATE $\J\gets$ ResolveAddress(instruction, $F_\theta,R$)
\STATE $v\gets$ ReadWriteOrCall($F_\theta,\J$, instruction)
\STATE $R\gets$ UpdateMemory($R,v$)
\ENDWHILE
\STATE \textbf{return} Output($R$)
\end{algorithmic}
\end{algorithm}

Algorithm~\ref{alg:main} summarizes discovery through execution. Alignment and verification precede execution. The system retains addresses for functions that require the original network and packages independent subgraphs as standalone functions. After elementary instruction training, neither the target nor the compiler changes.

For precise control of internal results, the network's output can provide feedback. Given target $y^*$ and write $\delta_t$, the measured readout is
\begin{equation}y_t=F_\theta(x;\J,\delta_t).\end{equation}
We estimate the response to writes by local perturbations and update the write from the residual,
\begin{equation}
\delta_{t+1}=\delta_t+\eta J_t^\dagger(y^*-y_t),
\end{equation}
where $J_t^\dagger$ is the regularized generalized inverse of the local response matrix. Only the intermediate variables written by the program change. The target parameters remain fixed.
\begin{figure*}[t]\centering
\includegraphics[width=\linewidth]{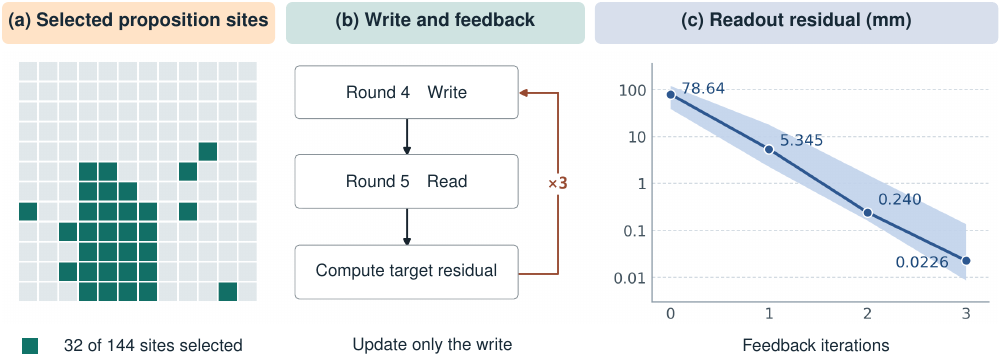}
\caption{Writing and correcting propositions. (a) The program selects 32 of 144 sites. (b) It writes changes at these sites and adjusts them using downstream results. (c) Measurements from 311 localization runs on LIBERO-Plus. The logarithmic axis shows Euclidean distance from the internal localization readout to the program target. The line shows the median and shading the interquartile range (Appendix~D.1).}\label{fig:feedback}
\end{figure*}

\subsection{NFunc Programming System}\label{sec:nfunc}
NFunc provides a common implementation for describing, packaging, invoking, and composing neural functions. Each function declares its purpose, inputs, outputs, dependencies, and invocation mode. Implementations can be computations within a network, extracted subgraphs, entire networks, or programs combining neural functions with conventional algorithms.

Developers call all functions through one interface. The compiler parses programs, checks interfaces and dependencies, and generates execution plans. The runtime loads functions, schedules computations, manages memory, and transfers data between modules.

For example, a developer can combine a tipping decision extracted from a dynamics predictor with binary search.
{\small
\begin{verbatim}
def critical_force(x, low, high):
    for _ in range(20):
        force = (low + high) / 2
        if will_tip(x, force):
            high = force
        else:
            low = force
    return high
\end{verbatim}
}
The computation in \tip{} comes from learned dynamics. If the predicate is monotone and the interval brackets the threshold, the program estimates the minimum force that tips the object. This program can itself be packaged as a neural function for other programs. Appendix~I describes the protocol, compilation, and reference implementation.

\section{Experiments}
We study discovery, programmability, and cross-domain reuse in controlled physics environments, image classification, speech, financial time series, language models, visual world models, and robotic manipulation. Unless stated otherwise, all targets remain frozen during execution. The appendices give experimental details and additional results.

\subsection{Discovering Neural Functions}
We first test discovery and alignment in a controlled environment with known physical laws. The target learns to predict future states from past observations without language or physical attribute labels.

With six directions and five speeds, all eight independently trained models developed 30 distinguishable motion clusters. We added 300 distractors to a dictionary of 30 target terms. With known operation relations and active observation feedback but no initial semantic pairs, the system recovered every correspondence in all 512 controlled calibration trials, using 30.88 successor observations on average (Appendices~A.1, A.2, and H.1).

We next examined computations in a visual world model trained by self-supervised prediction on individual robot skills. We clustered intermediate propositions without supervision and used independent physical records to interpret the groups (Table~\ref{t:168}).
\begin{table}[t]\tbl
\caption{Selected computations discovered in a visual world model.}\label{t:168}
\begin{tabularx}{\linewidth}{@{}lLcr@{}}\toprule
Category & Internal meaning & Metric & Value\\\midrule
Spatial & Gripper--drawer distance & $\rho$ & 0.891\\
Spatial & Gripper height & $\rho$ & 0.604\\
State & Drawer open & AUC & 0.958\\
State & Drawer closed & AUC & 0.932\\
Interaction & Gripper pushing drawer & AUC & 0.905\\
Containment & Bowl inside drawer & AUC & 0.847\\
Grasp & Moka pot held & AUC & 0.985\\
\bottomrule\end{tabularx}\end{table}
Some complex meanings emerged as propositions were refined. For the relation \emph{bowl inside drawer}, AUC rose from 0.484 to 0.663 to 0.847 over the first three levels, then fell to 0.672 at the fourth. Controlling for task progress yielded 0.728 (Appendix~B.1).

In an animal classifier, part readouts trained on other species identified representations of heads, legs, tails, and torsos in species excluded from readout training. Rank correlation with visible head area was 0.528 for head propositions and $-0.091$ for classification outputs alone.

We tested functional involvement by targeted replacement. Replacing only the sites of a target cluster transferred 82.53\% of the prediction change induced by reversing translation in the world model. Writing the same content at incorrect sites transferred 0.31\% (Appendix~B.2).

For the moka pot, an internal comparator signal detected whether the gripper held the object with 96.25\% accuracy. Replacing the relevant upstream proposition flipped 87 of 160 decisions. Neither misplaced replacements nor norm-matched random perturbations flipped any decisions (Appendix~B.3). We encapsulate this computation as \hold{}, with a defined return value for subsequent programs.

\subsection{Programming and Generalization}
Can external programs organize and modify verified computations to execute new tasks? In the controlled environment, we constructed 128 previously unseen conditional programs. Each chose a branch from the internal states of two objects and modified the motion of a specified object. All 921,600 cases across eight frozen models executed correctly. Removing any required proposition reduced accuracy to 0\% (Appendix~A.3).

\paragraph{Composing robot skills.}
In the LIBERO simulator \citep{r48}, training and calibration used only single skills. We wrote new programs for complete tasks. For the moka pot, direct dispatch looks up the identifiers for turning on the stove and placing the pot using existing semantic mappings, then invokes them in order. The full program decodes skill identifiers from predictions after dynamic addressing and proposition writes. Both use the same skill library, visual localizer, and motion executor.
\begin{table}[t]\tbl
\caption{Success on unseen tasks with instructions disabled, direct skill dispatch, or the full program.}\label{t:180}
\begin{tabularx}{\linewidth}{@{}Lrrr@{}}\toprule
Task & Disabled & Direct & Full\\\midrule
Turn on stove and place moka pot & 0\% & 92\% & 92\%\\
Turn on stove and place frying pan & 0\% & 96\% & 96\%\\
Place two different objects in a basket in sequence & 0\% & 94\% & 94\%\\
\bottomrule\end{tabularx}\end{table}
\begin{figure*}[t]\centering\includegraphics[width=\linewidth]{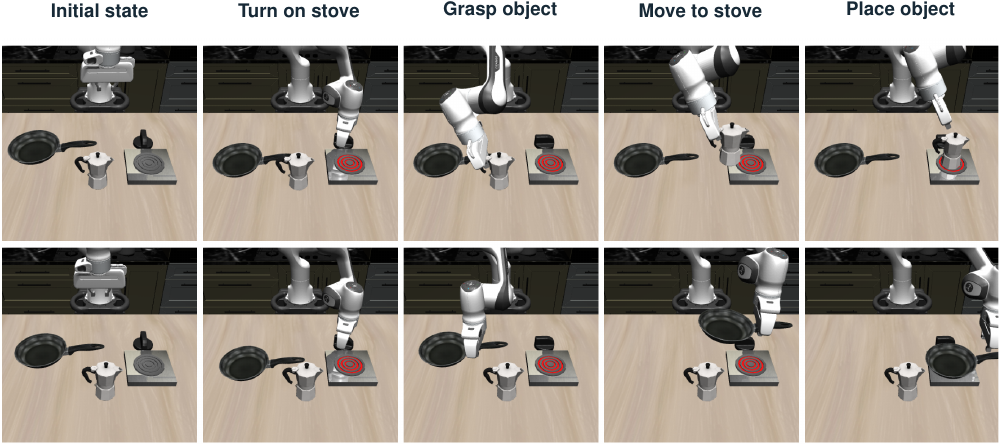}
\caption{A frozen model performs unseen task combinations. After turning on the stove, it places a moka pot (top) or a frying pan (bottom). We replayed the recorded initial states and action sequences in LIBERO.}\label{fig:stove}
\end{figure*}

Success rates matched task by task (Table~\ref{t:180}, Figure~\ref{fig:stove}). When we varied target objects and execution order, the model invoked the prescribed sequence in all 120 trials and completed the physical task in 58. Programs can compose skills, but performance remains limited by the underlying skills (Appendix~C.1).

\paragraph{Deciding when to retry.}
We embedded the previously discovered grasp predicate directly into a robot controller.
{\small
\begin{verbatim}
grasp(object)
if not holding(object):
    adjust_position()
    grasp(object)
if holding(object):
    move_to(destination)
    release()
\end{verbatim}
}
A human wrote the control logic. The network supplied the judgment of grasp success.

\begin{figure*}[t]\centering\includegraphics[width=\linewidth]{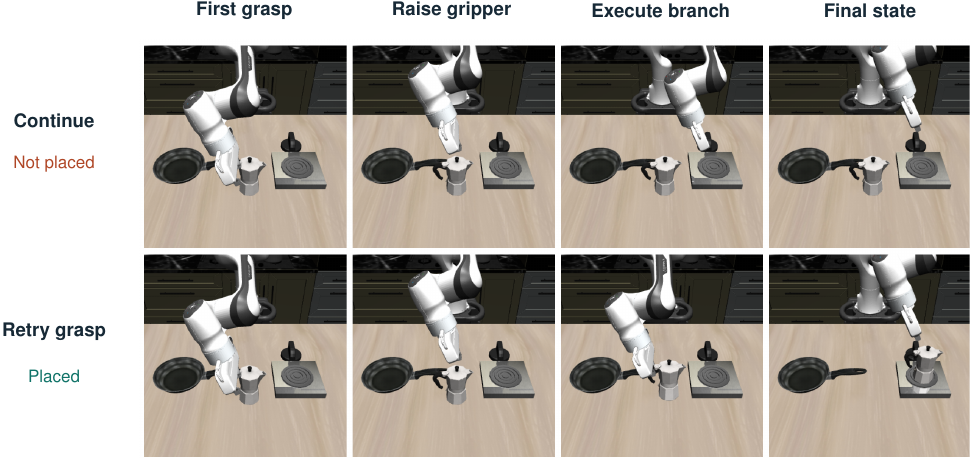}
\caption{Autonomous retry using a learned grasp predicate. Both simulation branches start from the same state with the same first-grasp disturbance. The upper branch proceeds with transport. The lower branch uses the return value of \hold{} to reposition, grasp again, and complete placement.}\label{fig:retry}
\end{figure*}

Across 120 conditions with normal or disturbed first grasps, success rose from 54.17\% to 95.00\%. For disturbed first grasps alone, it rose from 20.00\% to 93.33\%. Inverting the predicate reduced overall success to 27.50\%. Targeted modification of an upstream proposition lowered success to 72.50\%, while a misplaced intervention caused no decrease (Figure~\ref{fig:retry}, Appendix~C.2).

\paragraph{Adapting to scene changes.}
On LIBERO-Plus \citep{r49}, auxiliary visual observations supplied localization targets. We modified internal propositions involved in localization to recover performance lost under environmental changes.
\begin{table}[t]\tbl
\caption{LIBERO-Plus success by localization intervention.}\label{t:193}
\begin{tabularx}{\linewidth}{@{}Lrrrr@{}}\toprule
Change & $n$ & Original & Misplaced & Targeted\\\midrule
Viewpoint & 95 & 9.47\% & 9.47\% & 73.68\%\\
Lighting & 91 & 64.84\% & 65.93\% & 92.31\%\\
Background & 78 & 58.97\% & 58.97\% & 66.67\%\\
Layout & 23 & 65.22\% & 60.87\% & 78.26\%\\
Distractors & 26 & 53.85\% & 53.85\% & 69.23\%\\
Overall & 313 & 45.69\% & 45.69\% & 77.32\%\\
\bottomrule\end{tabularx}\end{table}
Across 313 official perturbations, correction improved success by 31.63 percentage points. Changing only the write sites returned success to 45.69\% (Table~\ref{t:193}). Paired comparisons showed that correction rescued 104 failures and disrupted five previously successful trials.

\begin{figure}[t]\centering\includegraphics[width=\linewidth]{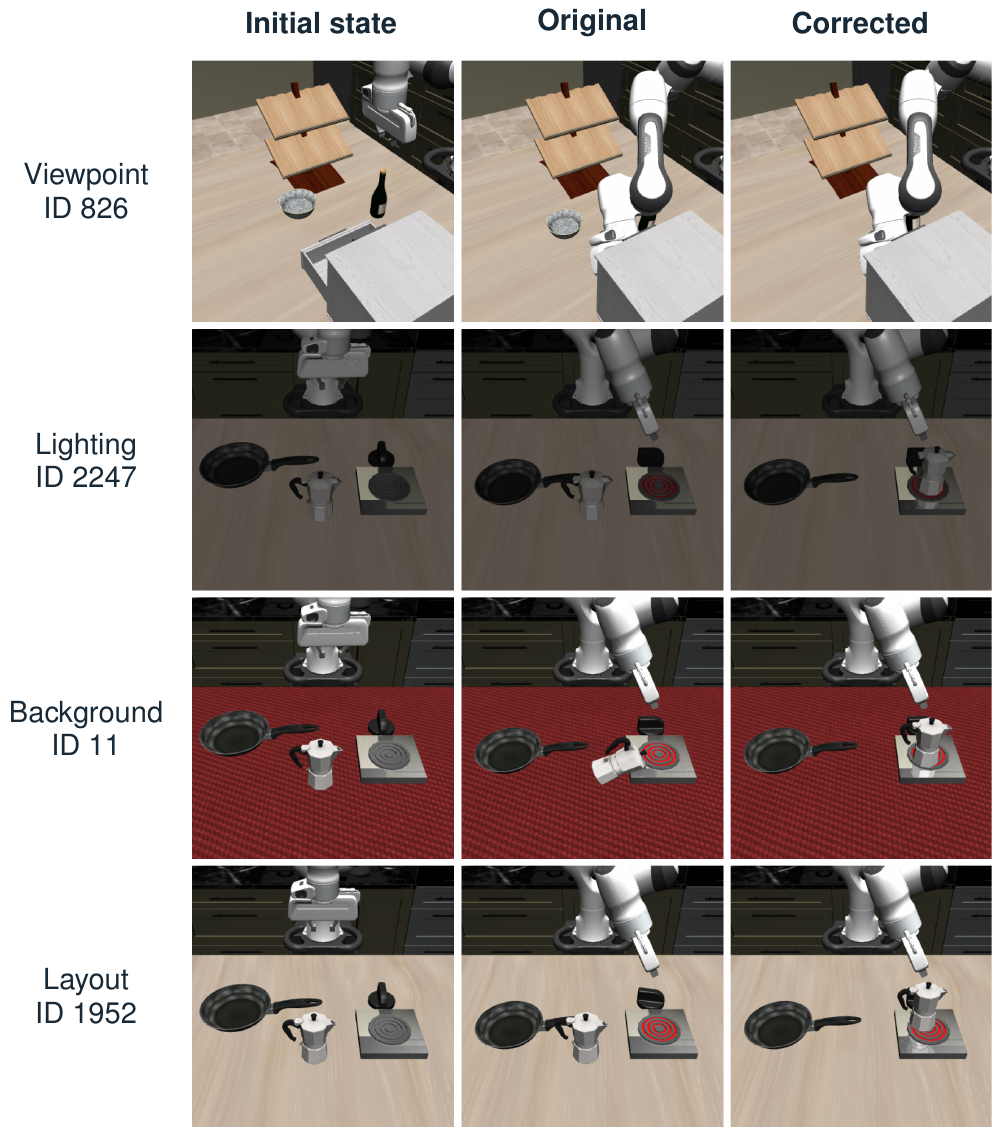}
\caption{Four simulation replays in which correction rescued a failure. Each row shows the shared initial state, original final state, and corrected final state. The first task places a black bowl in a drawer and closes it. The other three turn on the stove and place a moka pot. Labels give official perturbation IDs.}\label{fig:env}
\end{figure}

For the 49 layout and distractor conditions, original localization, misplaced correction, and targeted correction completed 29, 28, and 36 tasks, respectively. Appendix~D details the sites and supplementary perturbations. Modifying internal localization computations thus recovered some lost capability with the original parameters frozen (Figure~\ref{fig:env}).

\subsection{Extracting and Reusing Neural Functions}\label{sec:reuse}
The preceding experiments mainly access running networks. Can we extract a computation and use it independently in conventional code?

\paragraph{From trajectories to critical force.}
We simulate a rectangular rigid body subject to a horizontal force in two dimensions, with a fixed pivot and no sliding. Given mass, dimensions, point of application, damping, force, and duration, the network predicts the next 1.5 seconds of motion. Training uses only trajectory targets, with no tipping labels or critical-force prediction task.

After freezing the network, we cluster branch responses and use terminal displacement in predicted trajectories to orient the candidate semantics. Dependency analysis and screening of 24 predefined parallel branches identify a subgraph that consistently detects tipping. We export it as
\begin{equation}
\mathtt{will\_tip}(x,F)\to\{0,1\},
\end{equation}
where $x$ describes the body and loading conditions and $F$ is the horizontal force.

Across 768 force conditions for 384 newly sampled objects, all standalone decisions matched the original branch. Of these, 767 matched the simulator (99.87\%). For all 164 test pairs in which changing the force changed the true outcome, both decisions were correct.

\begin{figure*}[t]\centering\includegraphics[width=\linewidth]{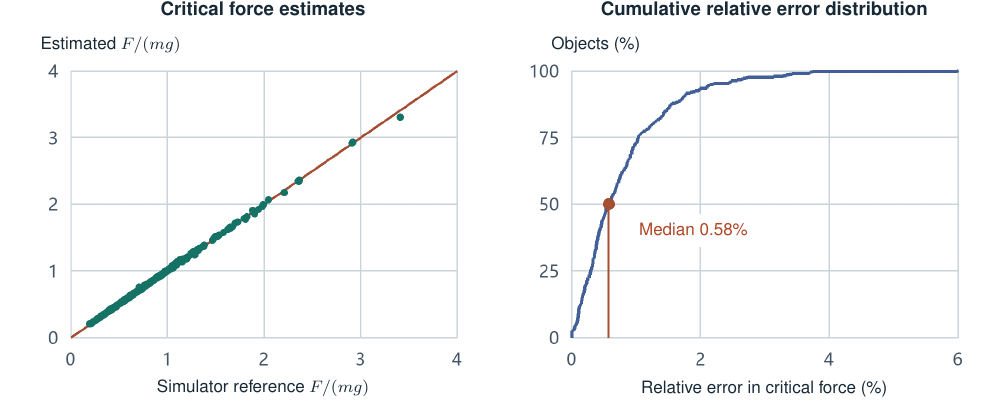}
\caption{Critical force estimates for 384 objects. Left, forces are normalized by object weight. The diagonal marks agreement with the simulator. Right, the fraction of objects whose relative error is at most the indicated threshold.}\label{fig:force}
\end{figure*}

We then pose a task absent from training. Given the physical properties of an object, find the minimum horizontal force that tips it,
\begin{equation}
F^*(x)=\inf\{F\mid\mathtt{will\_tip}(x,F)=1\}.
\end{equation}
Binary search solves this problem on a monotone interval (Appendix~E). Across 384 newly sampled objects, median relative error was 0.58\% (Figure~\ref{fig:force}). The network received no critical-force training or parameter updates.

Learned computations take different representational forms across domains. Callable interfaces allow programs to organize them at a higher level of abstraction. We investigate this principle across modalities, architectures, and independently trained models.

\paragraph{Speech.}
We trained a self-supervised spectrogram reconstruction network on recordings of spoken English digits without text, digit classes, or semantic labels. We linked propositions to digit concepts through spoken responses with known relations and wrote 128 new conditional programs into the frozen network. For example, the digit in one recording selects an arithmetic rule that modifies the proposition for a second recording.

For speakers unseen in training, response feedback progressively corrected the external semantic readout (Table~\ref{t:221}).
\begin{table}[t]\tbl
\caption{Semantic readout and new program decision accuracy by number of calibration recordings for unseen speakers.}\label{t:221}
\begin{tabularx}{\linewidth}{@{}Lrr@{}}\toprule
Recordings & Semantic readout & New decisions\\\midrule
0 & 69.48\% & 60.47\%\\
10 & 75.79\% & 67.39\%\\
20 & 82.10\% & 74.90\%\\
40 & 86.23\% & 80.25\%\\
80 & 90.20\% & 85.64\%\\
\bottomrule\end{tabularx}\end{table}
Writing the program results into the target and regenerating spectrograms through its original decoder raised target-digit recognition from 59.21\% to 85.17\%. We constructed response relations indirectly from dataset labels. Behavioral feedback thus helped establish a semantic interface through which a network trained only for reconstruction could execute external conditional rules (Appendix~F.1).

\paragraph{Financial time series.}
We gave trained probabilistic forecasters a rule to widen the future predictive distribution when recent volatility exceeds earlier volatility and narrow it otherwise. Interventions identified units controlling distribution scale. We compiled the same rule for Transformer, CNN, and RNN forecasters.

On historical data from 2015--2024, an average of 93.49\% of predictive distributions across six frozen models changed in the prescribed direction. Reversing the instruction reduced agreement with the original rule to 5.75\%. The same conditional program thus ran across architectures (Appendix~F.2).

\paragraph{Language model memory.}
To test an architecture outside the NSM family, we edited the frozen Qwen2.5 model \citep{r51}. Given six letter--digit bindings, we directly modified value vectors at known attention-cache addresses while keeping the input text and parameters fixed. The model then answered according to the program's new bindings. Of all 720 permutations, 720 in Chinese and 719 in English were entirely correct. Each test required all six answers to be correct. This demonstrates temporary knowledge editing and programmable reorganization of pretrained memory (Appendix~F.3).

\paragraph{Transferring a program between modalities.}
Can a rule learned in one modality run in another? We built independent systems for motion sensor data and recorded digits. Their input formats and representation spaces differ, and we supplied no sample-level cross-modal pairs. We constructed shared state-transition laws, matched functions using relations among propositions, and translated motion operations for the speech system.
\begin{table}[t]\tbl
\caption{Program transfer from motion to speech.}\label{t:237}
\begin{tabularx}{\linewidth}{@{}Lr@{}}\toprule
Alignment condition & Target accuracy\\\midrule
No program transfer & 2.14\%\\
No shared behavioral law & 13.79\%\\
128 shared relation observations & 73.33\%\\
512 shared relation observations & 81.95\%\\
Output conversion with known mapping & 81.35\%\\
\bottomrule\end{tabularx}\end{table}
Shared computational relations allowed operations learned in the source system to run on the target (Table~\ref{t:237}). In this experiment the controlled environment supplied those relations (Appendix~G.1).

\paragraph{Combining knowledge from multiple sources.}
In Push-T \citep{r50}, we changed both control direction and dynamic response, exposing a trained model to an unfamiliar controller. A visual world model inferred the directional change from proposition interventions and actual observations. Independent displacement sensor records supplied the controller's response speed and temporal profile.

We translated both sources into operations on the internal action representations of pretrained LeWM \citep{r47} and combined them in a single control program. The recipient required no retraining under the joint change.
\begin{table}[t]\tbl
\caption{Knowledge transfer and fusion in frozen LeWM.}\label{t:246}
\begin{tabularx}{\linewidth}{@{}Lrr@{}}\toprule
Knowledge supplied & Error $\downarrow$ & Within 10 units $\uparrow$\\\midrule
Original LeWM & 19.41 & 23.1\%\\
Direction only & 13.94 & 37.5\%\\
Dynamic response only & 19.08 & 24.4\%\\
Both sources & 6.89 & 81.8\%\\
\bottomrule\end{tabularx}\end{table}
Across 533 goals requiring substantial object motion, fusion reduced mean placement error by 64.5\% and raised the fraction within ten grid units from 23.1\% to 81.8\% (Table~\ref{t:246}, Appendix~G.2). Each source had experienced only one change. Extracting, translating, and combining their knowledge allowed the frozen recipient to handle a combination neither source had encountered alone.

\section{Conclusion}
We introduce neural network programmability and a framework for implementing it. Unsupervised concept discovery, semantic alignment, and internal interventions turn learned computations into callable neural functions. A neural compiler and conventional languages organize these functions into programs. Experiments in robotics, dynamics, vision, speech, and financial time series demonstrate task composition, adaptation, and cross-model knowledge transfer with frozen targets. Some functions run independently and work with conventional algorithms to solve problems beyond the training objective. These findings suggest a direction for increasing AI capabilities beyond scaling parameter counts.

\section*{Limitations and Future Work}
We primarily study networks of limited size. Larger models trained on more complex tasks may develop a richer set of high-level functions. We plan to investigate how to discover, extract, and directly program computations in large networks, especially large language models. We also aim to dynamically align language models with arbitrary sensory modalities without additional training. We envision natural language as a common programming interface, a large language model as the central scheduler, and domain networks as computational units that can share, compose, and continually extend knowledge and computation across modalities.

\section*{Code and Resources}
\begin{tabularx}{\linewidth}{@{}L l@{}}\toprule
\textbf{Neural Network Programming} & \href{https://github.com/3800656636/neural-network-programming}{GitHub repository}\\
\multicolumn{2}{@{}p{\linewidth}@{}}{Experiment code, experimental records, weights trained by the author, and reproduction tools.}\\\midrule
\textbf{NFunc} & \href{https://github.com/3800656636/NFunc}{GitHub repository}\\
\multicolumn{2}{@{}p{\linewidth}@{}}{Neural network programming protocol, compiler, runtime, and SDK.}\\\bottomrule
\end{tabularx}

\nocite{*}
\bibliography{references}
\bibliographystyle{icml2026}
\clearpage
\onecolumn
\appendix
\counterwithin*{table}{section}
\counterwithin*{figure}{section}
\renewcommand{\thetable}{\thesection\arabic{table}}
\renewcommand{\thefigure}{\thesection\arabic{figure}}
\renewcommand{\theHtable}{app.\thesection.\arabic{table}}
\renewcommand{\theHfigure}{app.\thesection.\arabic{figure}}
\captionsetup{hypcap=false}
\section{Semantic Calibration and Program Execution in a Controlled Environment}
\subsection{Proposition Discovery and Dictionary Construction}
Six directions and five speeds define 30 motion states. The target predicts displacement from observation histories. For each trained model we collect internal propositions and the displacements they induce in the native decoder. Distances between displacement responses define adjacency. Connected components yield candidate functional clusters, and the normalized mean proposition of each cluster serves as its address representation. The clustering radius is 2.5 times the median norm of displacement prediction errors on the discovery set.

Each model uses 64 independent calibration settings. The candidate dictionary contains 330 words. Operation relations are known, but the mapping between words and internal cluster indices is unknown. Each query selects two anonymous states and observes the successor after an operation. We query 30 equal-index pairs first and solve for mappings compatible with the observations. If multiple solutions remain, we choose a pair for which two solutions predict different successors. We stop when the solution is unique, no discriminating query remains, or the budget of 40 queries is exhausted.

\subsection{Query Strategies and Identifiability}
Full recovery requires all 30 matches to be correct. Indistinguishable mappings are recorded as unresolved. Each method uses its own query budget. Exact duplicates test whether the system recognizes naming ambiguity. Near duplicates retain a small number of distinguishing relations.
\par\medskip\noindent\begin{minipage}{\linewidth}\tbl
\captionof{table}{Effect of the dictionary and successor queries on complete calibration.}\label{t:319}
\begin{tabularx}{\linewidth}{@{}Lrrr@{}}\toprule
Dictionary and query strategy & Mean queries & Full recovery & False acceptances\\\midrule
Original, active & 30.88 & 512/512 & 0\\
Original, 40 random & 40.00 & 254/512 & 0\\
Original, 40 predetermined & 40.00 & 455/512 & 0\\
Original, 88 random & 88.00 & 509/512 & 0\\
Exact duplicate, active & 30.89 & 0/512 & 0\\
Near duplicate, active & 31.15 & 512/512 & 0\\
\bottomrule\end{tabularx}\end{minipage}\par\medskip
Active selection used at most 33 successor observations with the original dictionary. Under exact duplication, none of the 512 trials accepted a unique mapping. Recovery rates are conditional on the operation relations and successor observations supplied by the controlled environment.

\subsection{Scoring Conditional Programs}
After calibration, each model runs 128 conditional programs. Each program covers all $30\times30$ state combinations of two objects. A case is correct if the Euclidean distance between the resulting and target displacements is at most 0.1. A program passes only if all 900 cases are correct. All 1,024 program runs passed with complete inputs. Removing the required proposition for either the first or the second object led to zero passes in each ablation.

\section{Discovery, Naming, and Intervention for Visual Propositions}
\subsection{Proposition Hierarchy and Physical Readouts}
The visual world model uses V-JEPA 2.1 representations \citep{r46}. We train the predictor and adapt the visual encoder using only single-skill histories, reserving composite trajectories for testing. For each time window, we collect 256-dimensional propositions at 144 sites in each of five inference rounds. We center by round, normalize to unit length, and pool samples, rounds, and spatial positions for hierarchical clustering. Branching factors of 5, 4, 3, and 3 yield 5, 20, 60, and 180 nodes, respectively.

Clustering uses no physical quantity names. To name clusters, we use physical records from the first 40 single-skill trajectories in each of the bowl and drawer groups. We select the cluster and response direction most strongly associated with each quantity. We freeze these choices, compute metrics separately on 50 composite trajectories, and average over valid trajectories. Continuous quantities use Spearman rank correlation and binary judgments use area under the ROC curve. The final row of Table~\ref{t:168} uses separate grasp tests (Appendix~B.3).
\par\medskip\noindent\begin{minipage}{\linewidth}\tbl
\captionof{table}{Cross-task readout in the original and independently retrained models. Node IDs refer to the original.}\label{t:328}
\begin{tabularx}{\linewidth}{@{}Lrrrr@{}}\toprule
Physical quantity & Node & Original & 95\% interval & Retrained\\\midrule
Gripper--drawer distance & 1.3 & 0.891 & 0.883--0.898 & 0.887\\
Gripper height & 4.1.1 & 0.604 & 0.576--0.628 & 0.782\\
Drawer open & 1.3 & 0.958 & 0.945--0.969 & 0.988\\
Drawer closed & 4.1.3.2 & 0.932 & 0.911--0.950 & 0.616\\
Gripper pushing drawer & 1.3 & 0.905 & 0.886--0.922 & 0.925\\
Bowl inside drawer & 5.1.2 & 0.847 & 0.827--0.868 & 0.830\\
\bottomrule\end{tabularx}\end{minipage}\par\medskip
Confidence intervals use 2,000 trajectory-level resamples. We select nodes separately at each level using single-skill data, so candidates at different levels need not share a branch. To control for task progress, we divide relative time into 20 bins per trajectory and compare states within the same bin. The matched AUC for detecting a bowl inside the drawer is 0.728.

\subsection{Translation Reversal and Address Controls}
We sample six windows from each of 50 composite trajectories. With image history fixed, we reverse the signs of the three translational components in the last action segment. We run both actions and write propositions from the reversed run into selected sites of the original run. Given native predictions $y_i$ and $y'_i$ and post-write prediction $\widetilde y_i$, the fraction of prediction change transferred is
\begin{equation}
R=1-\frac{\sum_i\lVert\widetilde y_i-y'_i\rVert_2^2}{\sum_i\lVert y_i-y'_i\rVert_2^2}.
\end{equation}
The misplaced control averages forward and backward circular shifts of the same sites along the spatial index. The parent control draws the same number of sites from the same parent node. After reclustering or independent retraining, we match addresses by Jaccard similarity of cluster membership using single-skill training trajectories alone. We then perform replacements on held-out composite trajectories.
\par\medskip\noindent\begin{minipage}{\linewidth}\tbl
\captionof{table}{Fraction of the prediction change transferred under translation reversal.}\label{t:335}
\begin{tabularx}{\linewidth}{@{}Lrrrr@{}}\toprule
Model and clustering & Address & Targeted & Matched parent sample & Misplaced\\\midrule
Original, archived clusters & 2.4 & 82.53\% & 63.47\% & 0.31\%\\
Original, reclustered & 4.1 & 89.47\% & 79.37\% & 0.44\%\\
Retrained, reclustered & 4.3 & 81.66\% & 64.19\% & 0.27\%\\
\bottomrule\end{tabularx}\end{minipage}\par\medskip

\subsection{Detecting Whether the Gripper Holds an Object}
Development data determine the address, direction, and threshold of a final-round gate. For the moka pot, a gate value below 0.5 at site 91 indicates a successful hold. We calibrated the direction using physical records from the development set. Independent validation uses 80 new initial states with one standard grasp and one grasp with a random horizontal offset per state. A stable hold requires both fingers to contact the designated object and the object to rise more than 4.5 cm in at least eight of ten verification steps.
\par\medskip\noindent\begin{minipage}{\linewidth}\tbl
\captionof{table}{Grasp decisions and flips after replacing a single upstream site.}\label{t:339}
\begin{tabularx}{\linewidth}{@{}Lrrrrr@{}}\toprule
Model and object & Correct & AUC & Targeted flips & Misplaced flips & Random flips\\\midrule
Original, moka pot & 154/160 & 0.985 & 87 & 0 & 0\\
Retrained, moka pot & 154/160 & 0.986 & 97 & 0 & 0\\
Original, frying pan & 69/160 & 0.396 & 7 & 0 & 1\\
\bottomrule\end{tabularx}\end{minipage}\par\medskip
The two grasps from the same initial state supply replacements for each other. A flip means the decision changed, irrespective of whether it became correct. A gripper-aperture control was correct 159 times for the moka pot. Directly transferring the predicate to the frying pan gave 69 correct decisions. The main-text program uses the predicate only for the moka pot.

\section{Composite Programs and Grasp Retries}
\subsection{Skill Instructions and Program Scope}
During single-skill training, we collect proposition differences between neutral and specified action conditions. We subtract the within-sample mean from log difference energy to form the addressing target, train the addressing network for 500 steps, and select the top 32 sites. The writer takes the selected 256-dimensional representations, instruction encoding, and current stage. A two-layer Transformer with six attention heads per layer outputs all site changes in one forward pass.

We train the writer for 2,450 steps. The first 700 minimize normalized proposition difference error. We then feed the writes back into the frozen network. Let $L_\delta$ denote difference error and $d_+,d_-,d_0$ the normalized distances to the target, alternative candidate, and neutral outputs. The subsequent objective is
\begin{equation}
L=d_++0.15L_\delta+0.6\max\{0,0.29+d_+-\min(d_-,d_0)\}.
\end{equation}

For the stove tasks, we cluster NSM responses, align them with action semantics, and extract skills from single-skill demonstrations to build a library. The two-object basket task uses a pre-established object dictionary and single-skill trajectory library.

After freezing instruction and skill interfaces, the external program specifies objects and call order. Direct dispatch looks up skill IDs by action meaning, bypassing dynamic addressing and proposition writes. The full program selects skills through dynamic addressing, internal writes, and decoding network predictions. Both share the skill library, visual localizer, and motion executor and retain visual localization correction. The comparison tests whether neural instructions reproduce the dispatch behavior of an existing interface.

The stove tasks require turning on the stove before placing the designated object in the target region. Both goals must hold at termination. The basket task requires both objects to end inside the basket. Across 100 tests of the two stove tasks, each method succeeded 94 times.

In 120 independent tests varying objects and order, call logs determine skill selection and order, and the final simulator state determines completion. All 120 followed the program. The first object remained in the basket in 81 trials, the second in 89, and both in 58.

\subsection{How the Holding Predicate Changes the Execution Branch}
We test a standard grasp and a disturbed first grasp from each initial state. After the first grasp, we save a decision point and run two branches, continuing transport and retrying the grasp. Each rule selects a branch by its return value at that point. The two branches yield 240 runs shared by all rules. We also record online executions for targeted and misplaced replacements.
\par\medskip\noindent\begin{minipage}{\linewidth}\tbl
\captionof{table}{Branch choices and task completion at fixed decision points.}\label{t:353}
\begin{tabularx}{\linewidth}{@{}Lrrrrr@{}}\toprule
Branch rule & Retries & Standard & Disturbed & Total successes & Success rate\\\midrule
Never retry & 0 & 53/60 & 12/60 & 65/120 & 54.17\%\\
Always retry & 120 & 33/60 & 49/60 & 82/120 & 68.33\%\\
Gripper aperture & 51 & 58/60 & 53/60 & 111/120 & 92.50\%\\
Holding predicate & 54 & 58/60 & 56/60 & 114/120 & 95.00\%\\
Inverted predicate & 66 & 28/60 & 5/60 & 33/120 & 27.50\%\\
Targeted replacement & 115 & 37/60 & 50/60 & 87/120 & 72.50\%\\
Misplaced replacement & 54 & 58/60 & 56/60 & 114/120 & 95.00\%\\
\bottomrule\end{tabularx}\end{minipage}\par\medskip
In online execution, targeted replacement changed 61 branch decisions and misplaced replacement changed none. They completed 87 and 114 tasks, respectively, matching the results computed from the recorded branches.

\begin{center}\begin{minipage}{\linewidth}\centering
\includegraphics[width=.86\linewidth]{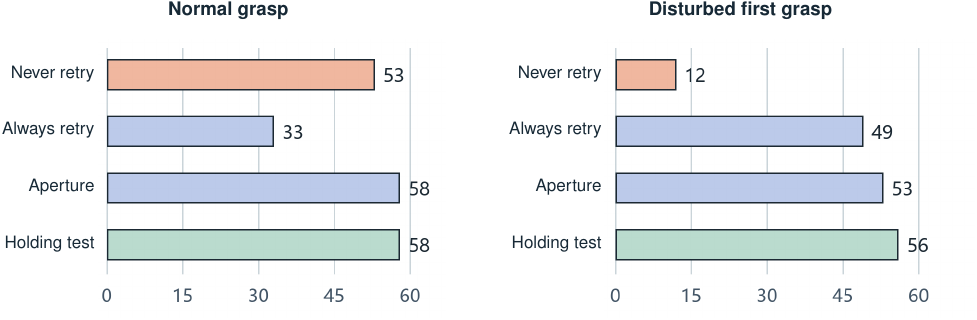}
\captionof{figure}{Tasks completed under different retry rules. Both panels use the same 60 initial states.}
\end{minipage}\end{center}

\section{Correcting Internal Propositions in Unfamiliar Environments}
\subsection{Observation Sources and Write Sites}
All groups use identical scenes, initial states, and observation budgets. Original localization estimates a translation correction from main-view representations. We calibrate an auxiliary visual estimator using end-effector positions recorded in single-skill trajectories. At test time, wrist-camera images provide hand position and relative displacement. The program constructs a target from this estimate, writes changes at 32 sites in round four, and reads localization in round five. Finite differences estimate how writes affect two translation components. We apply three corrections from the residual between the target and current output. Final compensation is limited to 26 mm per control axis.

The misplaced condition circularly shifts addresses by 53 of 144 sites without changing content. Both write conditions use the same images and target compensation. Table~\ref{t:193} computes success within each category and aggregates over individual conditions.

Of 313 paired comparisons, both methods succeeded in 138, only correction succeeded in 104, only original localization succeeded in five, and both failed in 66.

Figure~\ref{fig:feedback}(a) shows the sites selected for black-bowl task 826. Panel (c) includes the 311 cases that reached localization. The other two did not trigger localization and remain in Table~\ref{t:193}. Iteration zero denotes the initial write. Median residuals between the four readouts and auxiliary target were 78.643, 5.345, 0.240, and 0.0226 mm. These residuals measure agreement with the specified target. The simulator independently determines task completion.

\subsection{Repeated Tests and Additional Perturbations}
\par\medskip\noindent\begin{minipage}{\linewidth}\tbl
\captionof{table}{Separate results for original scenes, official perturbations, and additional conditions.}\label{t:365}
\begin{tabularx}{\linewidth}{@{}Lrrrrr@{}}\toprule
Test condition & Cases & Original successes & Corrected successes & Original rate & Corrected rate\\\midrule
Original scenes & 100 & 96 & 91 & 96.00\% & 91.00\%\\
Official perturbations & 313 & 143 & 242 & 45.69\% & 77.32\%\\
Retest of three types & 264 & 159 & 216 & 60.23\% & 81.82\%\\
Object appearance & 80 & 73 & 65 & 91.25\% & 81.25\%\\
Multiple factors & 80 & 32 & 56 & 40.00\% & 70.00\%\\
\bottomrule\end{tabularx}\end{minipage}\par\medskip
The retest covered viewpoint, lighting, and background changes, with success counts increasing from 35, 70, and 54 to 82, 77, and 57, respectively. We scored the 80 appearance changes and 80 multifactor changes separately. Correction produced fewer successes in original scenes and under appearance-only changes.

\section{Dynamics Subgraph and Critical Force Search}
\subsection{Training and Function Extraction}
A rectangular rigid body rotates about a fixed, nonsliding pivot in two dimensions. Inputs comprise mass, width, height, relative height of the force application point, damping, duration, and horizontal force. The network predicts corner trajectories at 30 times over 1.5 seconds. We use 49,152 training conditions, 4,096 calibration conditions, and 384 separately sampled test objects. Training uses trajectory error alone. The simulator counts a rotation through 90 degrees as tipping.

We separately project and cluster the representations of 24 parallel branches into two groups on the calibration set. Predicted terminal horizontal displacement determines the orientation of the groups. We replace each candidate branch's representation with the opposite centroid and compare effects on predicted displacement. We select branch 19 and retain its upstream computations. Binary outputs from the exported function and the original branch agree in all 768 conditions.

The original dynamics network has 164,340 parameters. The extracted function has 6,785, approximately 4.13\% of the original count.

\subsection{Binary Search and Independent Physical Criteria}
Let $r=F/(mg)$ denote force relative to weight. Holding body properties fixed, we query the predicate on $[0,6]$. If the midpoint force tips the object, we keep the lower half of the interval. Otherwise we keep the upper half. We perform 12 iterations per object. A fourth-order Runge--Kutta integrator provides the simulation reference. We check 97 equally spaced points, then 33 equally spaced points in the first interval where the decision changes.

Each test object has two additional loading conditions for classification. Relative error is the absolute force error divided by the reference force for that object. We bracketed the threshold for all 384 objects and observed no reverse flips on the reference grid. This monotonicity check applies only to the tested objects and range.
\par\medskip\noindent\begin{minipage}{\linewidth}\tbl
\captionof{table}{Comparison on the same objects with identical search budgets.}\label{t:376}
\begin{tabularx}{\linewidth}{@{}Lrrr@{}}\toprule
Decision method & Correct & Accuracy & Median relative force error\\\midrule
Static approximation & 591/768 & 76.95\% & 43.81\%\\
Impulse approximation & 721/768 & 93.88\% & 20.01\%\\
Full trajectory predictor & 768/768 & 100.00\% & 0.49\%\\
Standalone tipping function & 767/768 & 99.87\% & 0.58\%\\
\bottomrule\end{tabularx}\end{minipage}\par\medskip
The standalone function classified both conditions correctly for all 164 pairs whose true tipping state changed with force. The full trajectory predictor had slightly lower critical-force error. The standalone function completed the search without running the other branches.

\section{Speech, Financial Time Series, and Language Models}
\subsection{Response Feedback for Unseen Speakers}
The Free Spoken Digit Dataset \citep{r54} contains six speakers, ten digits, and 50 recordings per speaker per digit. In each fold we hold out one speaker, reserve 80 of their 500 recordings as calibration candidates, and keep the remaining 420 fixed across calibration budgets. We compute accuracy separately in each of six folds and report the arithmetic mean. Spectrogram reconstruction uses no class labels. We construct subsequent response relations from digit labels.

Each calibration recording has two known response operations. We map the response recordings' class scores back to input digits using the respective operation mappings, average the two score vectors, and choose the highest-scoring digit as a candidate label. We update the external readout by kernel ridge regression with $K(u,v)=\exp(6(u^\top v-1))$, centered and normalized inputs, and regularization coefficient 0.05.

Each of 128 programs contains a branch condition and two digit mappings. For each program, we independently shuffle two sets of test recordings to form 420 pairs. The first recording selects the mapping and the second identifies the proposition to modify. Table~\ref{t:221} reports single-recording digit readout and two-recording program decisions separately. We score recognition of decoded spectrograms independently.

\begin{center}\begin{minipage}{\linewidth}\centering
\includegraphics[width=.88\linewidth]{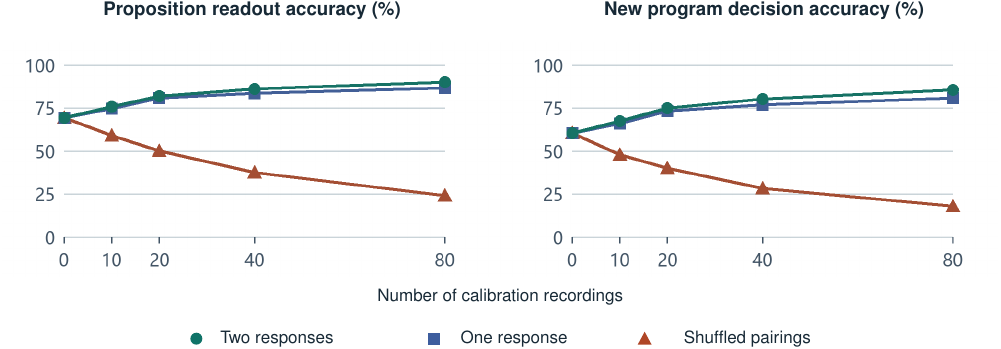}
\captionof{figure}{Effects of two responses, one response, and shuffled pairings on calibration. The horizontal axis gives the number of calibration recordings. All groups share the same held-out recordings.}
\end{minipage}\end{center}

\subsection{Conditional Rules and Distribution Scale}
Six models combine three architectures (Transformer, CNN, and GRU) with two random seeds. Each history contains 20 observation days. Comparing standard deviations over the last ten and first ten days determines whether to increase or decrease forecast scale. We intervene on candidate propositions one at a time on development data and select the address and direction by their effects on scale. At execution, we interpolate the final-round proposition toward the target center with weight 0.25.

The main test period spans 2015--2024 and comprises 124 time blocks. Each block contains ten series, with the next 20 observation days used for evaluation. For each window, we compare mean predictive scale before and after intervention. Agreement scores 1, reversal scores 0, and no change scores 0.5. We evaluate forecast quality separately by the negative log-likelihood of future observations.
\par\medskip\noindent\begin{minipage}{\linewidth}\tbl
\captionof{table}{Directional agreement with the original rule in both conditions.}\label{t:389}
\begin{tabularx}{\linewidth}{@{}Lrr@{}}\toprule
Forecaster & Original instruction & Reversed instruction\\\midrule
Transformer & 85.32\% & 11.57\%\\
CNN & 96.73\% & 4.15\%\\
GRU & 98.43\% & 1.53\%\\
Six-model mean & 93.49\% & 5.75\%\\
\bottomrule\end{tabularx}\end{minipage}\par\medskip
Mean negative log-likelihoods were 1.5164 without intervention, 1.5158 under the original instruction, and 1.5203 under the reversed instruction. Directional agreement measures program execution. Actual observations independently determine predictive quality.

\subsection{Bindings in the Attention Cache}
One context specifies a bijection between six letters and six digits. We enumerate all 720 permutations and query all six letters in sequence for each one. Complete success requires all six answers to be correct. Permuting value vectors leaves the text, keys, and weights unchanged. Controls preserve the cache, move keys only, move keys and values together, or rewrite the text directly.
\par\medskip\noindent\begin{minipage}{\linewidth}\tbl
\captionof{table}{Complete successes over all permutations of six bindings.}\label{t:394}
\begin{tabularx}{\linewidth}{@{}Lrr@{}}\toprule
Operation & Chinese & English\\\midrule
Unchanged cache & 1/720 & 1/720\\
Permute keys only & 76/720 & 76/720\\
Permute keys and values & 1/720 & 1/720\\
Permute values only & 720/720 & 719/720\\
Rewrite text directly & 720/720 & 720/720\\
\bottomrule\end{tabularx}\end{minipage}\par\medskip
Selecting the highest score among the six digits or across the entire vocabulary yielded identical complete success counts. The input format determines cache addresses. Clearing the cache removes the edits.

\section{Cross-Modal Program Transfer and Multisource Knowledge Fusion}
\subsection{Matching Relations Between Motion and Speech}
In each round we randomly select eight of ten digits and assign them the motion system's transition relations. The other two remain outside the rule. We construct speech sequences from real recordings and sample the two systems independently. Matching accesses only anonymous proposition sequences. The generator uses digit identities to construct shared relations, and the evaluator uses true identities to score operations.

We choose eight speech clusters by frequency and count adjacent transitions in each system. For every permutation of eight states, we compute the log-likelihood of speech transition counts under the corresponding motion transition probabilities. We use the highest-scoring permutation to translate the source operation table into the speech system. Each held-out speaker has 16 sets of state relations, each tested with 32 programs.

Table~\ref{t:237} uses only recordings covered by the rule as its denominator. Of 500 recordings per round, 400 are covered. The other 100 test whether unspecified digits retain their outputs. After 512 relation observations, 82.69\% of unspecified outputs remained unchanged. Increasing the number of observations to 2,048 left target operation accuracy at 81.95\%.

\subsection{Control Direction and Temporal Response in Push-T}
Direction knowledge comes from eight calibration sets, each containing observed costs for four candidate transformations. We select the direction by mean cost and fit a two-dimensional rotation matrix by least squares. Displacement sensors independently record inputs and stepwise displacement in two control systems. Using only present and past inputs at each step, we fit two five-step lower triangular response matrices.

Given response matrices $D_0,D_1$, we solve $D_0B=D_1$ for the temporal transformation $B$. The direction transformation acts on two spatial coordinates at each step, and the temporal transformation acts across five steps. We apply their composition to the action representations of frozen LeWM. All methods predict outcomes for the same candidate action sequences and select the sequence minimizing distance between predicted final and goal representations.

We retrieve the selected object's final state from archived candidate trajectories. Placement error for a goal is the root mean squared distance between corresponding object markers. Table~\ref{t:246} includes cases with initial-to-goal marker distance of at least five grid units, totaling 238 scenes and 533 goals. We compute error per goal, then report the mean and the fraction within ten grid units.
\par\medskip\noindent\begin{minipage}{\linewidth}\tbl
\captionof{table}{Control direction and temporal response on the same candidate trajectories.}\label{t:406}
\begin{tabularx}{\linewidth}{@{}Lrr@{}}\toprule
Control condition & Placement error $\downarrow$ & Within 10 grid units $\uparrow$\\\midrule
Reversed direction with response correction & 19.78 & 21.8\%\\
Direction with scalar response & 6.88 & 81.4\%\\
Direction with full temporal response & 6.89 & 81.8\%\\
\bottomrule\end{tabularx}\end{minipage}\par\medskip
All groups use the same candidate action sequences and goals while varying the direction transformation and temporal response representation.

\section{Ablations of Semantic Alignment and Continuous Writes}
\subsection{Semantic Alignment}
In the controlled calibration experiment of Appendix~A.1, the system identifies the words corresponding to 30 motion states among 330 candidates. Structural matching filters mappings using known operation relations. When multiple mappings fit the observations, the system actively selects state combinations that distinguish them and queries the successor after the operation.
\par\medskip\noindent\begin{minipage}{\linewidth}\tbl
\captionof{table}{Effects of structural matching and observation feedback on dictionary recovery.}\label{t:412}
\begin{tabularx}{\linewidth}{@{}Lrrr@{}}\toprule
Method & Word accuracy & Full recovery & Mean queries\\\midrule
Random mapping & 0.32\% & 0.00\% & 0\\
Structural matching alone & 92.19\% & 40.63\% & 30.00\\
Random feedback alone & 82.27\% & 2.34\% & 40.00\\
Structure and random feedback & 94.73\% & 49.61\% & 40.00\\
Structure and active feedback & 100.00\% & 100.00\% & 30.88\\
\bottomrule\end{tabularx}\end{minipage}\par\medskip
Word accuracy is the fraction of the 30 target words matched correctly. Complete dictionary recovery is the fraction of trials with all 30 matches correct. Each successor observation counts as one query.

\subsection{One-Step Writing and Conditional Flow Matching}
Holding the addressing network and target fixed, we compare one-step difference prediction with conditional flow matching \citep{r39}. For each seed (904, 1904, and 2904), we test 1,488 elementary instructions and score the actual operation after writing.
\par\medskip\noindent\begin{minipage}{\linewidth}\tbl
\captionof{table}{Independent comparison of writing methods.}\label{t:417}
\begin{tabularx}{\linewidth}{@{}Lrr@{}}\toprule
Test & One-step write & Conditional flow matching\\\midrule
Single-skill instruction accuracy & 99.87\% & 99.44\%\\
Two stove tasks & 94/100 & 94/100\\
Official perturbations & 242/313 & 241/313\\
Perturbations with identical initial images & 240/310 & 239/310\\
\bottomrule\end{tabularx}\end{minipage}\par\medskip
Only the skill writer changes between groups. Localization correction remains identical. The stove tasks use identical initial states, images, and skill choices. After excluding three perturbations with differing initial images, the completion counts still differ by one.

\section{The NFunc Neural Network Programming System}
\subsection{Neural Function Representation and Programming Protocol}
NFunc exposes neural computations with different implementations through a common function description protocol. Each neural function has a unique identifier, a functional description, input and output constraints, and an execution method.
\par\medskip\noindent\begin{minipage}{\linewidth}\tbl
\captionof{table}{Neural function interface.}\label{t:423}
\begin{tabularx}{\linewidth}{@{}lL@{}}\toprule
Field & Meaning\\\midrule
Identifier & Unique neural function identifier\\
Version & Function version\\
Description & Functionality and semantics\\
Inputs & Input types, shapes, and meanings\\
Outputs & Output types, shapes, and meanings\\
Implementation & Concrete computation\\
Dependencies & Computational dependencies required for execution\\
\bottomrule\end{tabularx}\end{minipage}\par\medskip
A function may access the original network through a model adapter, run an independently extracted model, or execute a conventional program. Callers pass arguments and receive results through a shared interface.

\subsection{Compiler and Runtime}
\par\medskip\noindent\begin{minipage}{\linewidth}\tbl
\captionof{table}{Components of NFunc.}\label{t:427}
\begin{tabularx}{\linewidth}{@{}lL@{}}\toprule
Component & Role\\\midrule
NFunc Protocol & Function descriptions, interface declarations, and interaction conventions\\
NFunc Compiler & Interface checks, dependency resolution, and execution plans\\
NFunc Runtime & Function loading, scheduling, and program memory management\\
NFunc SDK & Function registration, model adaptation, and program development\\
\bottomrule\end{tabularx}\end{minipage}\par\medskip
An external program declares the required neural functions and their call relationships. The NFunc compiler checks input and output compatibility against function descriptions and translates the program into an execution plan. The runtime invokes implementations in dependency order and manages intermediate results and program state. For operations that access network internals, the neural compiler in Section~\ref{sec:compiler} determines addresses and write magnitudes.

\subsection{Composition and Reuse}
In the dynamics experiment of Section~\ref{sec:reuse}, we register the standalone tipping predicate as \fn{hinge.will\_tip} and combine it with binary search to create \fn{hinge.critical\_force}. Their computational relationship is
\begin{equation}
f_{\mathrm{critical}}=\op{BinarySearch}(f_{\mathrm{tip}},x,F_{\min},F_{\max}).
\end{equation}
Each function has its own input and output interface. The first accepts object parameters and force and returns a tipping decision. The second accepts object parameters and returns the critical force and a validity flag for subsequent use. The programming example in Section~\ref{sec:nfunc} uses 20 binary search iterations. Table~\ref{t:376} uses 12.

The Python reference implementation of NFunc, version 0.1.1, includes a draft neural function protocol, compiler, runtime, model adapter interface, and development examples. It currently supports explicitly registered functions and their composition.

\end{document}